\documentclass[journal]{IEEEtran}
\usepackage{amsmath,amssymb,graphicx,booktabs,array}
\usepackage{cite}
\usepackage{placeins} 
\usepackage[hidelinks]{hyperref}
\graphicspath{{figures/}}

\newcommand{\method}{\textsc{Echo-Trust}}
\newcommand{\E}{\mathbb{E}}
\newcommand{\R}{\mathbb{R}}
\newsavebox{\tblbox}
\newcommand{\tabfile}[3]{\begin{table}[tbp]\caption{#2}\label{tab:#1}\centering\sbox{\tblbox}{\footnotesize\input{table_#3.tex}}\ifdim\wd\tblbox>\columnwidth\resizebox{\columnwidth}{!}{\usebox{\tblbox}}\else\usebox{\tblbox}\fi\end{table}}
\newcommand{\widefile}[3]{\begin{table*}[tbp]\caption{#2}\label{tab:#1}\centering\sbox{\tblbox}{\footnotesize\input{table_#3.tex}}\ifdim\wd\tblbox>.95\textwidth\resizebox{.95\textwidth}{!}{\usebox{\tblbox}}\else\usebox{\tblbox}\fi\end{table*}}
\newcommand{\figfile}[3]{\begin{figure}[tbp]\centering\includegraphics[width=.96\columnwidth]{#1.pdf}\caption{#2}\label{fig:#3}\end{figure}}
\newcommand{\widefig}[3]{\begin{figure*}[tbp]\centering\includegraphics[width=.74\textwidth]{#1.pdf}\caption{#2}\label{fig:#3}\end{figure*}}
\begin{document}

\title{ECHO-TRUST: Cross-Fitted Intervention-Aware Evidence Routing for Robust Breast Ultrasound Recognition}

\author{Junhao Shen, Yuxin Gao, Tang Jie, Zhenyu Luo, and Wenbo Fang%
\thanks{All authors are with Wuhan University, Wuhan, China. Corresponding author: Wenbo Fang.}}
\maketitle

\begin{abstract}
Breast ultrasound recognition relies on visual cues across multiple spatial scales whose reliability shifts markedly under acquisition-related perturbations. A single classifier trained on concatenated features does not explicitly account for the distinct sensitivities of coarse echogenicity, fine texture, and oriented structural cues. We present \method, a multiscale probability mixture that estimates two complementary reliability costs for each scale-specific expert: conditional prediction error and expected probability drift under paired image interventions. Both supervisory targets are generated via source-image-grouped cross-fitting on the training cohort. At inference, reference-free reliability regressors estimate these costs from a single observed scan and its expert outputs---without access to an unperturbed counterpart or perturbation metadata---and an entropy-regularized allocation rule produces observation-specific mixture weights. We evaluate \method{} on real clinical breast ultrasound imagery from the BreastMNIST benchmark (MedMNIST v2), derived from 780 clinical ultrasound scans of 600 female patients in the Breast Ultrasound Images (BUSI) dataset, under the official partitions and five controlled perturbation families. On strictly held-out shadow-like and compound perturbations, \method{} achieves an area under the ROC curve (AUC) of 0.7974 and a Brier score of 0.1510, outperforming an augmented joint-feature classifier (0.7864 AUC, 0.1805 Brier). Uniform multiscale fusion attains 0.7977 AUC and 0.1542 Brier, with a paired source-image bootstrap 95\% interval of $[-0.0069, 0.0010]$ for the Brier difference between adaptive and uniform fusion. These results demonstrate that multiscale representation diversity and augmentation drive substantial robustness gains, while highlighting the statistical uncertainty of incremental adaptive routing in low-sample clinical ultrasound regimes.
\end{abstract}

\begin{IEEEkeywords}
Breast ultrasound, multiscale representation, cross-fitting, reliability estimation, probability fusion, distribution shift, controlled interventions.
\end{IEEEkeywords}

\section{Introduction}
\IEEEPARstart{U}{ltrasound} image interpretation integrates large-scale anatomical appearance, local echogenicity, tissue texture, and oriented structural boundaries. Because ultrasound appearance varies substantially with probe settings, attenuation, speckle characteristics, and post-processing, a recognition model that assigns fixed importance to all spatial scales becomes vulnerable when input quality degrades. Explicitly modeling the reliability of complementary visual representations is therefore a central challenge in medical image computing.

Deep learning and transfer learning have been widely applied to breast mass classification in ultrasound~\cite{byra2019,he2016}. However, standard end-to-end classifiers produce aggregate predictions without indicating which spatial scales remain trustworthy under image perturbations. Recent work on radiographic world models has highlighted the role of structured visual evidence in clinical reasoning~\cite{xi2026radiographic}. Here, we investigate a foundational upstream question: given a bank of complementary multiscale descriptors, can a single-image router estimate each expert's reliability under unseen perturbations?

Crucially, numerical stability alone is insufficient for reliability. A predictor may remain invariant under perturbation simply because it ignores discriminative cues or outputs an overconfident error; conversely, a valid predictor may appropriately revise its probability when diagnostic evidence is attenuated. We therefore decouple supervised \emph{prediction error} from paired \emph{intervention drift} as dual supervisory signals for reliability estimation, while recognizing that neither surrogate alone constitutes a clinical risk guarantee.

We introduce \method, a cross-fitted, intervention-aware evidence routing framework for binary breast ultrasound classification. Three scale-specific experts process complementary descriptors of coarse appearance, local texture, and oriented structure. To prevent in-sample optimism and data leakage across perturbed copies of the same scan, we generate out-of-fold predictions using source-image-grouped cross-fitting. During development, paired clean and perturbed scans supervise two reference-free reliability regressors predicting each expert's Brier error and squared probability drift. At inference, the router operates solely on the observed image and its three expert probabilities---requiring no clean reference, perturbation label, or severity level---and maps predicted costs to soft mixture weights via entropy-regularized optimization.

We evaluate \method{} on real clinical breast ultrasound scans from the BreastMNIST benchmark (MedMNIST v2)~\cite{yang2023}, derived from the clinical Breast Ultrasound Images (BUSI) dataset of 780 scans from 600 female patients~\cite{aldhabyani2020}. The compact cohort size makes grouped cross-fitting essential so that perturbed variants of the same source image never span training and holdout folds.

Our main contributions are fourfold:
\begin{itemize}
\item \textbf{Dual intervention-aware reliability targets:} We separate supervised Brier error from paired probability drift at the level of scale-specific ultrasound experts.
\item \textbf{Source-image-grouped cross-fitting:} We generate leak-free out-of-fold reliability targets and train reference-free single-image routers for inference.
\item \textbf{Entropy-regularized evidence allocation:} We map predicted reliability costs onto the probability simplex, enabling direct ablations against error-only, drift-only, and uniform fusion.
\item \textbf{Comprehensive real-ultrasound audit:} Across five perturbation families, three severities, and repeated draws on BreastMNIST (BUSI), we evaluate discrimination, calibration, class-specific sensitivity, weight allocation, and source-clustered bootstrap uncertainty.
\end{itemize}

\widefig{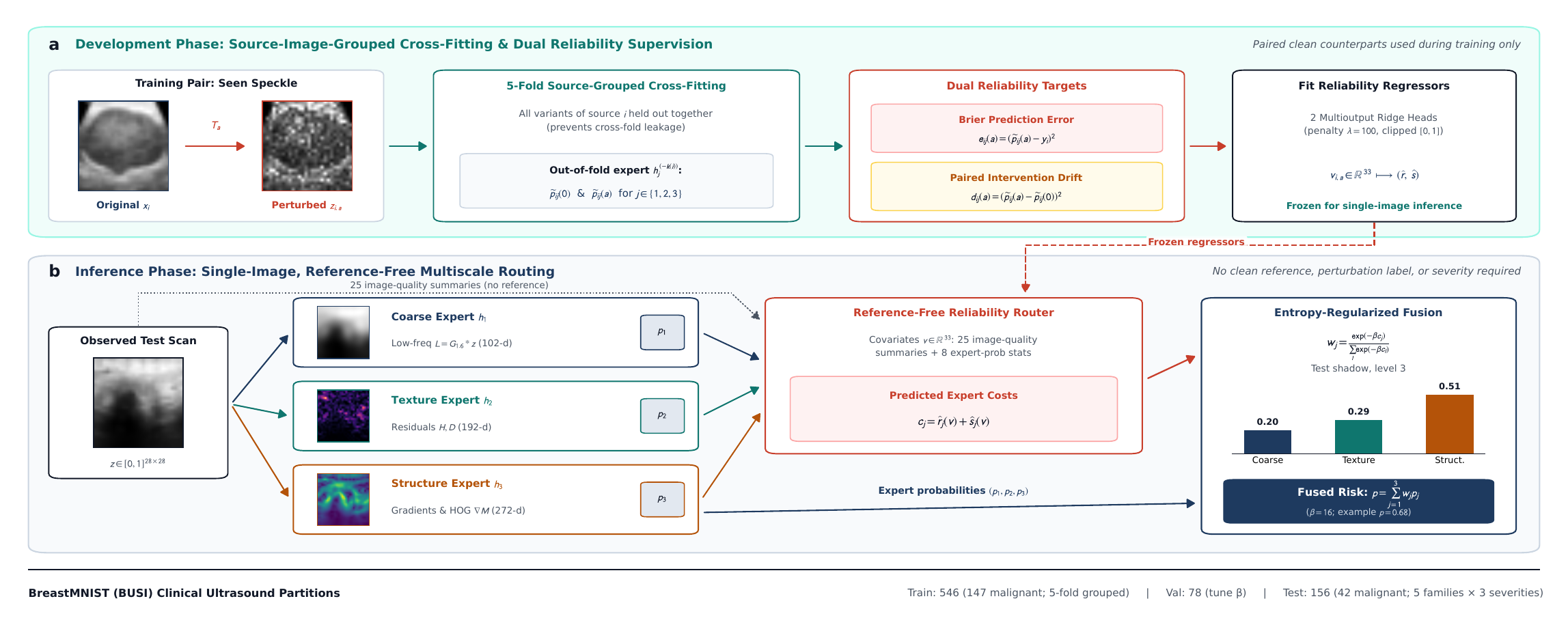}{Overview of \method. During training, paired original and perturbed ultrasound scans undergo source-image-grouped cross-fitting to generate out-of-fold Brier error and probability drift targets for three multiscale experts. At inference, reference-free reliability regressors estimate both costs from a single observed image and its expert outputs, driving entropy-regularized probability fusion.}{architecture}

\section{Related Work}

\subsection{Ultrasound Representation and Perturbation}
Speckle is a defining characteristic of ultrasound imaging, motivating local-statistics filtering~\cite{lee1980}, speckle-reducing anisotropic diffusion~\cite{yu2002}, and scale-space edge analysis~\cite{perona1990}, all of which underscore that coarse and fine image structures respond differently to smoothing and attenuation. Broader medical sensing research, such as compressed-domain pre-ADC eye parsing in A2CD-Gaze~\cite{ding2026a2cd}, similarly highlights the interplay between acquired signal representations and downstream recognition. Our work operates strictly on post-acquisition digital ultrasound images, using an oriented gradient descriptor inspired by histograms of oriented gradients~\cite{dalal2005} alongside coarse and texture branches. By keeping the three base experts lightweight and fixed in architecture, we cleanly isolate the behavior of reliability routing in a small-sample clinical regime.

\subsection{Robustness and Predictive Reliability}
Controlled corruption benchmarks~\cite{hendrycks2019} and dataset-shift evaluations~\cite{ovadia2019} demonstrate that predictive confidence and calibration~\cite{guo2017} frequently degrade under input perturbations. Deep ensembles~\cite{lakshminarayanan2017} can improve uncertainty estimation through model diversity, while shortcut learning~\cite{geirhos2020shortcut}, hidden stratification~\cite{oakden2020hidden}, and healthcare shift analyses~\cite{subbaswamy2020} emphasize auditing multiple failure modes rather than a single aggregate metric. Paired digital interventions provide controlled within-image contrasts on real ultrasound scans without claiming equivalence to multi-center scanner shifts.

\subsection{Expert Routing and Cross-Fitting}
Mixtures of local experts~\cite{jacobs1991} learn input-dependent combinations of predictors, and stacked generalization~\cite{wolpert1992} relies on out-of-sample base predictions to avoid overfitting second-stage combiners. Unlike selective classification~\cite{geifman2017}, which abstains on uncertain inputs, \method{} issues a fused prediction for every scan by estimating explicit, interpretable nonnegative reliability costs per expert.

\section{Methods}

\subsection{Problem Formulation}
Let $(x_i, y_i)$ denote a source breast ultrasound scan and its binary clinical label ($y_i = 1$ for malignant; $y_i = 0$ for benign or normal). An observed image is $z_{i,a} = T_a(x_i)$, where $T_a$ is a digital perturbation operator (with $T_0$ denoting the identity). Three scale-specific experts $h_j$ ($j \in \{1,2,3\}$: coarse, texture, structure) produce probability estimates $p_{ij}(a) = h_j(\phi_j(z_{i,a})) \in [0,1]$. We form an observation-specific convex mixture:
\begin{equation}
 p_i(a) = \sum_{j=1}^{3} w_j(z_{i,a})\, p_{ij}(a), \qquad w_j \geq 0, \quad \sum_{j=1}^{3} w_j = 1.
\end{equation}

\subsection{Multiscale Evidence Decomposition}
Each $28 \times 28$ grayscale scan normalized to $[0,1]$ is decomposed via discrete Gaussian smoothing (reflection padding) at two scales:
\begin{align}
 L &= G_{1.6} * z, \qquad M = G_{0.7} * z, \\
 H &= z - M, \qquad D = M - L,
\end{align}
separating low-frequency appearance ($L$), high-frequency residual texture ($H$), and band-pass detail ($D$). Let $\mathcal{S}_k(A)$ denote concatenated block mean, standard deviation, and mean absolute value over a nonoverlapping $k \times k$ grid, and $\mathcal{M}_k(A)$ denote block means alone. The three complementary descriptors are:
\begin{align}
 \phi_1(z) &= [\mathcal{S}_4(L),\, \mathcal{M}_7(L),\, \mathcal{Q}(L)] \in \R^{102}, \\
 \phi_2(z) &= [\mathcal{S}_4(H),\, \mathcal{S}_4(D),\, \mathcal{S}_4(|H|),\, \mathcal{S}_4(|D|)] \in \R^{192}, \\
 \phi_3(z) &= [\mathcal{H}_4(M),\, \mathcal{S}_4(g),\, \mathcal{S}_4(g_x),\, \mathcal{S}_4(g_y)] \in \R^{272},
\end{align}
where $\mathcal{Q}(L)$ comprises five intensity quantiles ($0.05, 0.25, 0.50, 0.75, 0.95$), $(g_x, g_y)$ are finite differences of $M$ with magnitude $g = (g_x^2 + g_y^2)^{1/2}$, and $\mathcal{H}_4(M)$ aggregates gradient magnitudes into eight unsigned orientation bins across $4 \times 4$ spatial blocks. Features are standardized per fold, and each expert is an $L_2$-regularized logistic regression classifier ($C = 0.03$) trained under unweighted loss to preserve empirical prevalence.

\subsection{Source-Image-Grouped Cross-Fitting}
Let $\{\mathcal{I}_k\}_{k=1}^{5}$ be a five-fold stratified partition of the training source indices. For each fold $k$, all original and perturbed variants of every source image $i \in \mathcal{I}_k$ are held out simultaneously while fitting $h_j^{(-k)}$ on the remaining four folds. The out-of-fold prediction is
\begin{equation}
 \widetilde{p}_{ij}(a) = h_j^{(-k(i))}\!\left(\phi_j(T_a(x_i))\right).
\end{equation}
Evaluating both $\widetilde{p}_{ij}(a)$ and $\widetilde{p}_{ij}(0)$ with the same held-out model ensures paired drift reflects input sensitivity rather than inter-fold model variance.

\subsection{Dual Intervention-Aware Reliability Targets}
From out-of-fold predictions, we construct two nonnegative targets per expert:
\begin{align}
 e_{ij}(a) &= \left(\widetilde{p}_{ij}(a) - y_i\right)^2, \label{eq:err} \\
 d_{ij}(a) &= \left(\widetilde{p}_{ij}(a) - \widetilde{p}_{ij}(0)\right)^2. \label{eq:drift}
\end{align}
Here $e_{ij}(a)$ captures Brier prediction error and $d_{ij}(a)$ measures paired numerical drift relative to the expert's clean prediction ($d_{ij}(0) = 0$). Their conditional expectations $r_j(v) = \E[e_{ij}(a) \mid v_{i,a} = v]$ and $s_j(v) = \E[d_{ij}(a) \mid v_{i,a} = v]$ are estimated from a 33-dimensional reference-free covariate vector $v_{i,a}$ comprising 25 image-quality summaries (intensity quantiles, dispersion, near-zero/near-one fractions, gradient and multiscale residual energies, row/column variability, and quadrant summaries) plus 8 probability-derived features (three expert probabilities, their distances from 0.5, and across-expert standard deviation and range). Two standardized multioutput ridge regressors~\cite{hoerl1970} (penalty $\lambda = 100$) yield clipped estimates:
\begin{equation}
 \widehat{r} = \operatorname{clip}_{[0,1]}(A_r^\top v + b_r), \qquad
 \widehat{s} = \operatorname{clip}_{[0,1]}(A_s^\top v + b_s).
\end{equation}

\subsection{Entropy-Regularized Evidence Allocation}
Combining both squared-probability costs as $c_j = \widehat{r}_j + \widehat{s}_j$, we solve an entropy-regularized allocation on the simplex $\Delta_3$:
\begin{equation}
 \min_{w \in \Delta_3} \sum_{j=1}^{3} w_j c_j + \beta^{-1} \sum_{j=1}^{3} w_j \log(3 w_j),
 \label{eq:cost}
\end{equation}
whose closed-form solution for concentration $\beta > 0$ is
\begin{equation}
 w_j = \frac{\exp(-\beta c_j)}{\sum_{l=1}^{3} \exp(-\beta c_l)}.
 \label{eq:weight}
\end{equation}
As $\beta \to 0$, weights approach uniform fusion; larger $\beta$ concentrates mass on lower-cost experts. By convexity of squared loss,
\begin{equation}
 \left(\sum_{j=1}^{3} w_j p_j - y\right)^2 \leq \sum_{j=1}^{3} w_j (p_j - y)^2,
 \label{eq:bound}
\end{equation}
so minimizing weighted expected error optimizes a convex upper-bound surrogate rather than exact mixture error---explaining why uniform averaging can remain competitive when experts make complementary errors. Moreover, because weights themselves vary with the input, mixture drift decomposes as
\begin{equation}
 (w^a)^\top p^a - (w^0)^\top p^0 = (w^a)^\top (p^a - p^0) + (w^a - w^0)^\top p^0,
\end{equation}
meaning expert-level drift regularization does not strictly bound total mixture drift.

\subsection{Final Fitting and Validation}
After cross-fitting, the three experts are refitted on the complete original and augmented training set, while the reliability regressors remain fixed from cross-fitting. For Error-only, Drift-only, and \method{}, $\beta \in \{1, 2, 4, 8, 16, 32\}$ is selected on the official validation set (clean plus seen-family perturbations at training severities) by minimizing pooled Brier score.

\section{Experimental Protocol}

\tabfile{splits}{Official BreastMNIST (BUSI) image-level partitions. Malignant is positive; normal and benign are combined as the negative class.}{splits}
\widefig{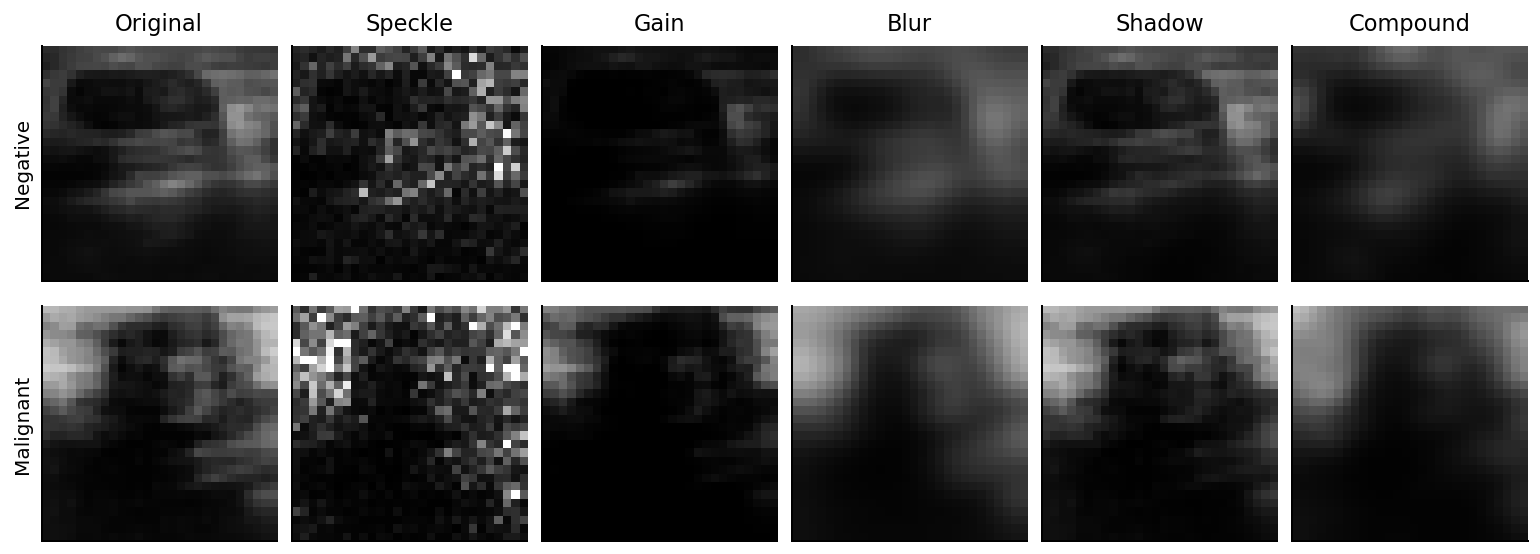}{Representative real clinical breast ultrasound scans from BreastMNIST (BUSI) alongside the five digital perturbations at severity 3.}{examples}

\subsection{Real Clinical Breast Ultrasound Dataset}
All experiments use \textbf{BreastMNIST} from MedMNIST v2~\cite{yang2023}, derived from the clinical Breast Ultrasound Images (\textbf{BUSI}) dataset collected from 600 female patients (aged 25--75)~\cite{aldhabyani2020}. The benchmark contains 780 grayscale ultrasound scans ($28 \times 28$) partitioned into 546 training (147 malignant), 78 validation, and 156 test images (42 malignant), combining normal and benign scans into the negative class (Table~\ref{tab:splits}). Because distributed MedMNIST arrays omit patient identifiers, patient-level clustering cannot be independently verified.

\subsection{Controlled Digital Interventions}
We define five image-domain perturbations on intensities in $[0,1]$ (clipped to $[0,1]$), summarized in Table~\ref{tab:protocol} and Figure~\ref{fig:examples}:
\begin{enumerate}
\item \emph{Speckle-like multiplicative noise}: pixelwise multiplication by $\exp(\epsilon)$, $\epsilon \sim \mathcal{N}(-\sigma^2/2, \sigma^2)$, $\sigma = 0.20 l$ at severity $l$.
\item \emph{Gain-like intensity remapping}: $x^\gamma$ with $\gamma = \exp(\pm 0.25 l)$ and per-draw random sign.
\item \emph{Blur}: Gaussian smoothing with standard deviation $0.50 l$ pixels.
\item \emph{Shadow-like attenuation} (held out): multiplication by $1 - 0.22 l\, A(u,v)$, where
\begin{equation}
 A(u,v) = \exp\!\left[-\frac{(v-c)^2}{2(2 + 1.1 l)^2}\right] \sigma_{\mathrm{log}}\!\left(\frac{u-t}{1.5}\right),
\end{equation}
with $c \sim U(5,22)$ and $t \sim U(5,15)$.
\item \emph{Compound} (held out): sequential application of shadow-like attenuation, multiplicative noise, and blur at severity $l$.
\end{enumerate}

Training and validation include originals plus two draws per seen family (speckle-like, gain-like, blur) at severities $l \in \{1,2\}$ (13 observations per source). Testing evaluates originals plus three draws per family across all five families and severities $l \in \{1,2,3\}$ (46 observations per source).

\begin{table}[t]
\caption{Controlled intervention schedule across development and test cohorts.}
\label{tab:protocol}\centering\footnotesize
\begin{tabular}{lcl}
\toprule
Family & Development & Test levels\\
\midrule
Original & identity & 0\\
Speckle-like & 1, 2 & 1, 2, 3\\
Gain-like & 1, 2 & 1, 2, 3\\
Blur & 1, 2 & 1, 2, 3\\
Shadow-like & excluded & 1, 2, 3\\
Compound & excluded & 1, 2, 3\\
\bottomrule
\end{tabular}
\end{table}

\begin{table}[t]
\caption{Descriptor and router dimensions across the shared multiscale architecture.}
\label{tab:dims}\centering\footnotesize
\begin{tabular}{lrr}
\toprule
Representation & Dimensions & Readout\\
\midrule
Coarse & 102 & Logistic\\
Texture & 192 & Logistic\\
Structure & 272 & Logistic\\
Joint & 566 & Logistic\\
Router covariates & 33 & Ridge (2 heads)\\
\bottomrule
\end{tabular}
\end{table}

\subsection{Comparators, Metrics, and Clustered Uncertainty}
We compare nine predictors sharing identical partitions and intervention draws (Table~\ref{tab:dims}), implemented with standard numerical libraries and \texttt{scikit-learn}~\cite{pedregosa2011}: \textbf{Clean-joint} (concatenated features trained on originals only), \textbf{Aug-joint} (concatenated features trained on originals plus seen augmentations), individual augmented experts (\textbf{Coarse}, \textbf{Texture}, \textbf{Structure}), \textbf{Uniform} (equal-weight expert average), \textbf{Error-only} ($\widehat{r}_j$ routing), \textbf{Drift-only} ($\widehat{s}_j$ routing), and \textbf{\method} (joint $\widehat{r}_j + \widehat{s}_j$ routing).

We evaluate AUC, average precision (AP), accuracy, balanced accuracy, sensitivity, specificity (at threshold 0.5), Brier score~\cite{brier1950}, NLL~\cite{gneiting2007}, 10-bin positive-class ECE, mean absolute paired probability drift, and threshold-flip rate. Because repeated perturbations of a source image are dependent, paired Brier differences are averaged per source image and summarized with 2,000-resample source-image percentile bootstrap 95\% intervals ($N = 156$)~\cite{efron1993}.

\section{Results}

\tabfile{tune}{Validation pooled Brier score across concentration grid $\beta \in \{1,2,4,8,16,32\}$.}{tune}
\tabfile{clean}{Original-image test performance ($N = 156$). Lower is better for Brier, NLL, and ECE.}{clean}

\subsection{Validation Routing and Original-Image Performance}
Validation Brier minimization selects $\beta = 32$ for Error-only, $\beta = 1$ for Drift-only, and $\beta = 16$ for \method{} (Table~\ref{tab:tune}). On unperturbed test scans (Table~\ref{tab:clean}), Clean-joint attains the highest clean AUC (0.8488) and lowest Brier score (0.1291), whereas Aug-joint drops to 0.8371 AUC and 0.1417 Brier. \method{} recovers 0.8442 AUC and 0.1356 Brier, outperforming Aug-joint while remaining slightly below Uniform in Brier (0.1343) and exhibiting lower malignant sensitivity (0.381 vs.\ 0.595 for Clean-joint) at the fixed 0.5 threshold.

\tabfile{seen}{Pooled test results on seen perturbation families (including held-out severity 3).}{seen}
\figfile{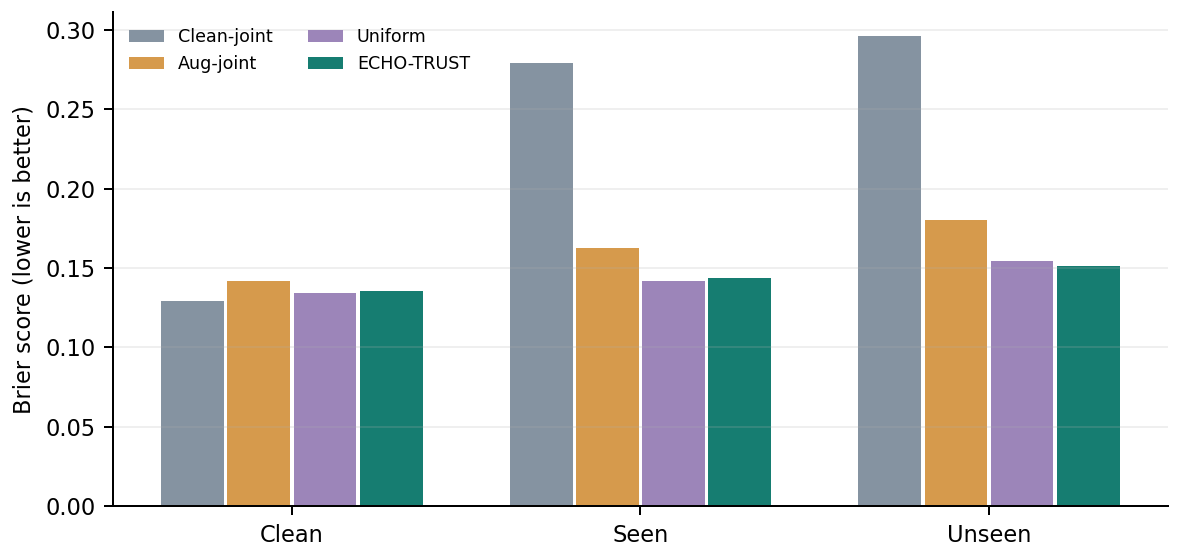}{Brier score across original, seen-family, and unseen-family test conditions.}{bar}

\subsection{Robustness on Seen Intervention Families}
On seen families (Table~\ref{tab:seen}; Figure~\ref{fig:bar}), Clean-joint degrades sharply to 0.6059 AUC and 0.2792 Brier, whereas Aug-joint improves to 0.7895 AUC and 0.1624 Brier. Individual experts yield Brier scores of 0.1534 (Coarse), 0.1555 (Texture), and 0.1620 (Structure). Uniform fusion lowers Brier further to 0.1418 (AUC 0.8139), slightly outperforming \method{} in Brier (0.1436) despite \method{} achieving the highest AUC (0.8165).

\tabfile{unseen}{Primary held-out-family comparison on strictly excluded shadow-like and compound perturbations.}{unseen}
\widefig{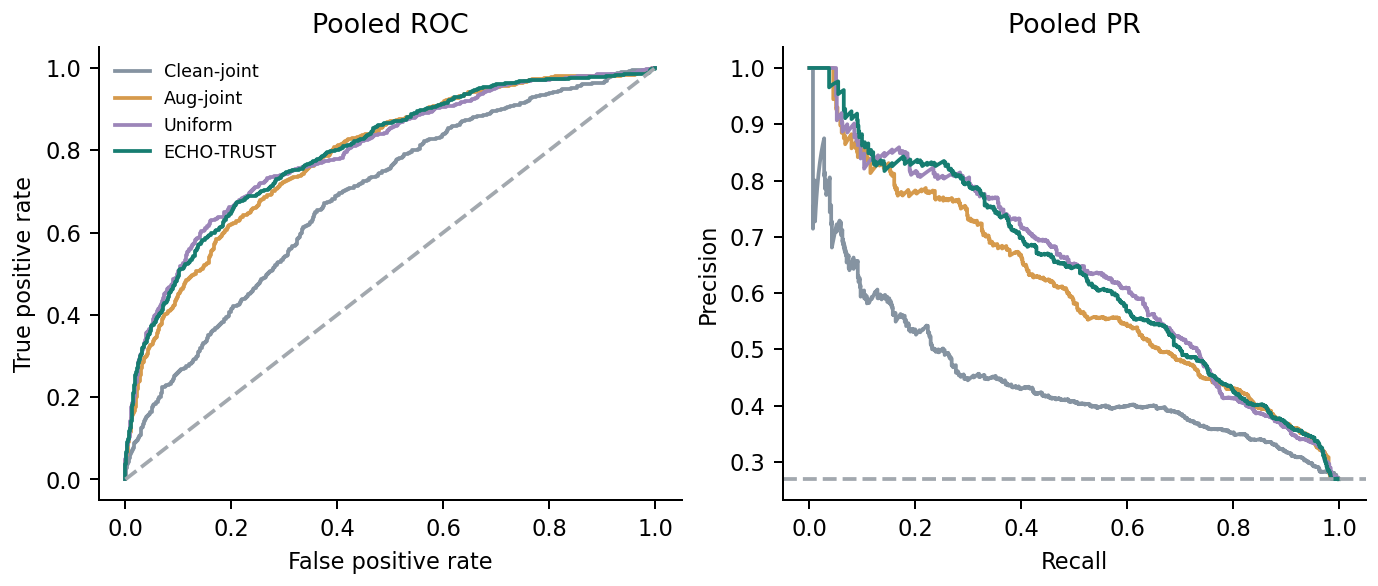}{Pooled ROC and precision--recall curves on held-out shadow-like and compound perturbations.}{roc}
\tabfile{sens}{Held-out-family sensitivity, specificity, and balanced accuracy at the fixed 0.5 threshold.}{sens}

\subsection{Generalization to Unseen Interventions}
On strictly held-out shadow-like and compound perturbations (Table~\ref{tab:unseen}; Figure~\ref{fig:roc}), Clean-joint yields 0.6850 AUC and 0.2962 Brier, while Aug-joint reaches 0.7864 AUC and 0.1805 Brier. \method{} achieves the lowest Brier score (0.1510) and lowest NLL (0.4706) among all methods, with 0.7974 AUC. Uniform fusion closely matches it (0.7977 AUC, 0.1542 Brier, 0.6412 AP vs.\ 0.6375 for \method{}) and retains higher malignant sensitivity (0.5635 vs.\ 0.5225; Table~\ref{tab:sens}).

\tabfile{brier3}{Brier score at held-out severity 3 stratified by perturbation family.}{brier3}
\tabfile{auc3}{AUC at held-out severity 3 stratified by perturbation family.}{auc3}
\widefig{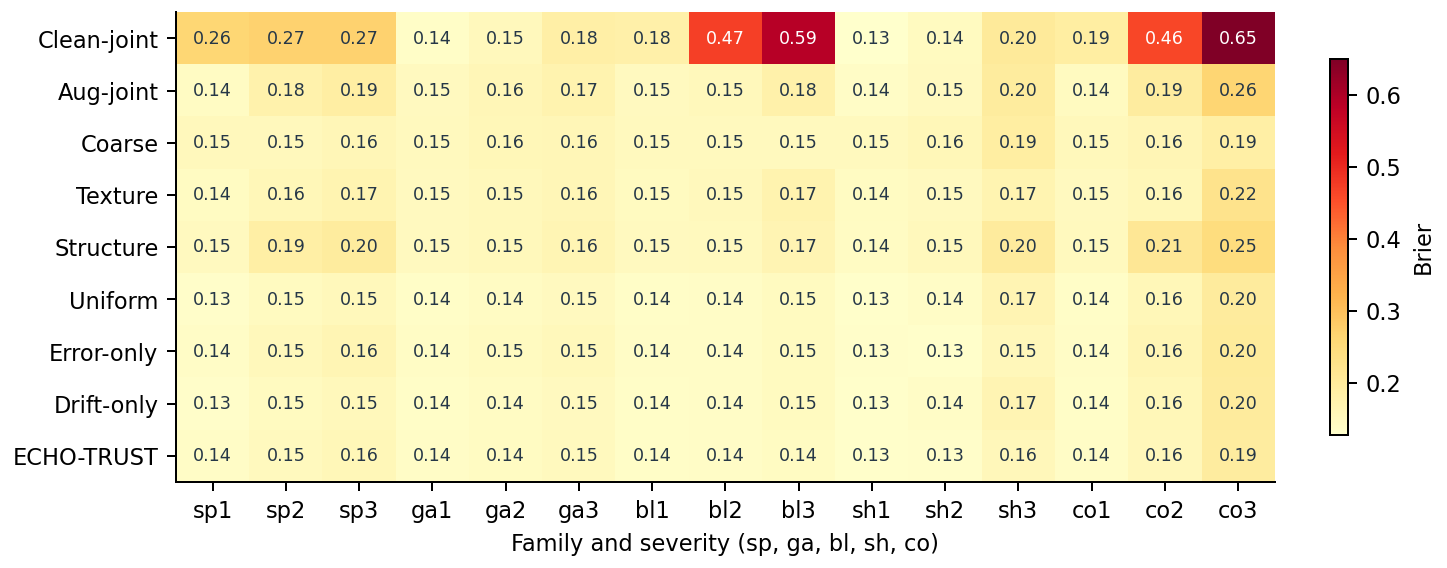}{Brier score matrix across methods, perturbation families, and severities.}{heat}
\widefig{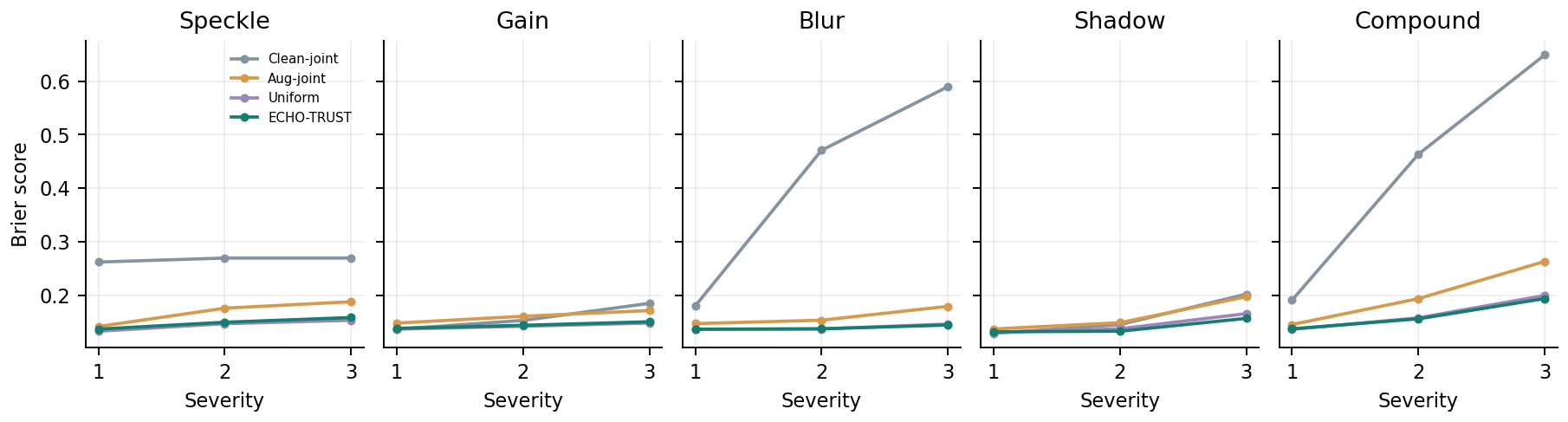}{Severity-dependent Brier score trajectories across all five perturbation families.}{severity}

\subsection{Severity-Specific Behavior and Calibration}
Tables~\ref{tab:brier3}--\ref{tab:auc3} and Figures~\ref{fig:heat}--\ref{fig:severity} confirm that no single expert dominates every perturbation: at severity 3, Coarse outperforms Texture under blur (0.150 vs.\ 0.173 Brier), whereas Texture outperforms Coarse under shadow-like attenuation (0.167 vs.\ 0.190). Across all corrupted observations (Table~\ref{tab:all_corrupted}), \method{} halves positive-class ECE relative to Uniform (0.0152 vs.\ 0.0311; Figure~\ref{fig:calibration}) while achieving nearly identical Brier (0.1465 vs.\ 0.1467) and slightly lower balanced accuracy (0.6778 vs.\ 0.6939).

\tabfile{all_corrupted}{Pooled performance across all corrupted test observations (five families, three severities).}{all_corrupted}
\figfile{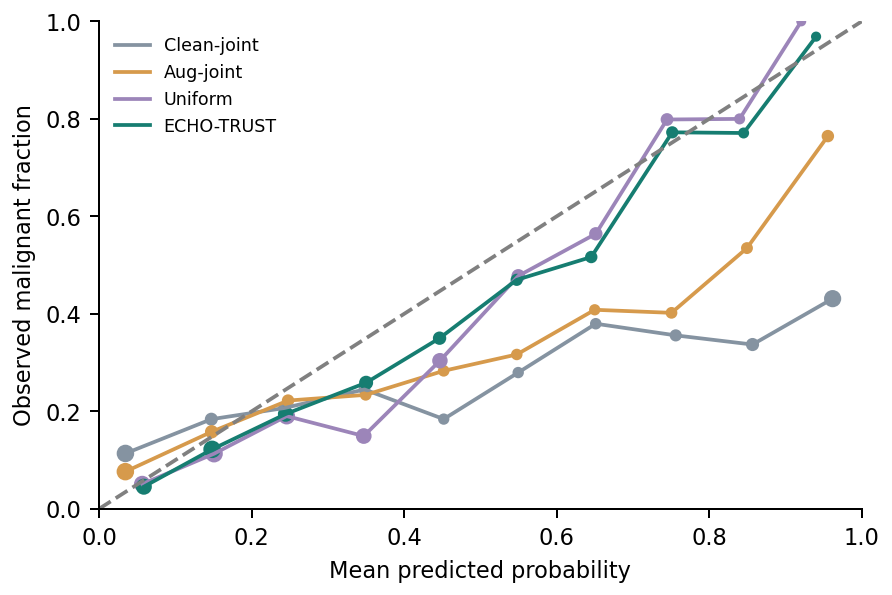}{Positive-class reliability diagram on held-out perturbations; marker area is proportional to bin occupancy.}{calibration}

\tabfile{weights}{Mean \method{} expert allocation and weight entropy (nats) at severity 3.}{weights}
\widefig{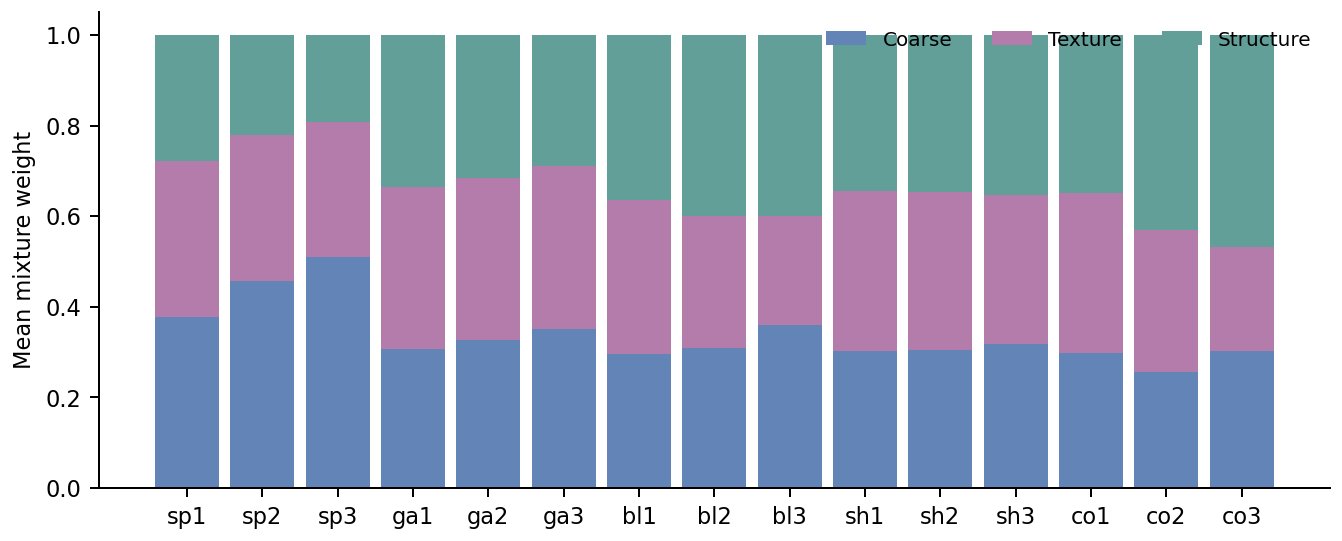}{Mean expert weight allocation across perturbation families and severities, estimated from a single observed scan.}{weights}

\subsection{Reliability Allocation and Paired Stability}
Table~\ref{tab:weights} and Figure~\ref{fig:weights} show that \method{} adapts weights meaningfully across image conditions: Coarse weight rises from 0.303 on originals to 0.511 under severe speckle-like noise, whereas Structure receives 0.467 under severe compound perturbation. Figure~\ref{fig:cost} audits predicted versus observed reliability costs on held-out conditions. Tables~\ref{tab:drifts}--\ref{tab:flips} and Figure~\ref{fig:violins} summarize paired probability drift and threshold-flip rates at severity 3.

\widefig{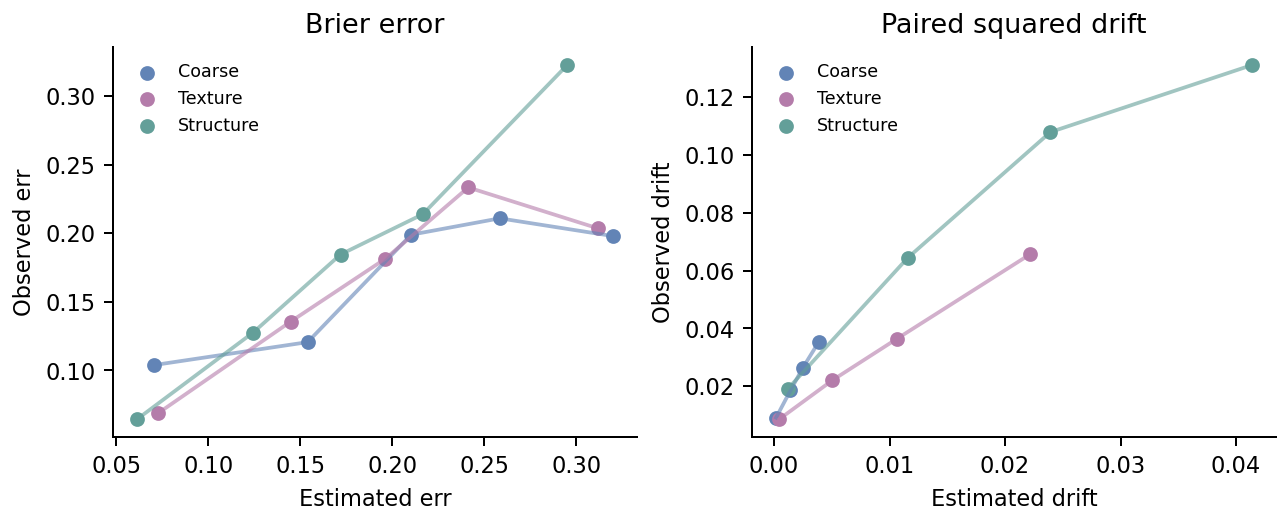}{Predicted versus observed expert Brier error and squared paired drift across predicted-cost quantile bins on held-out perturbations.}{cost}
\tabfile{drifts}{Mean absolute paired probability drift relative to clean predictions at severity 3.}{drifts}
\tabfile{flips}{Fraction of predictions crossing the 0.5 threshold relative to clean predictions at severity 3.}{flips}
\figfile{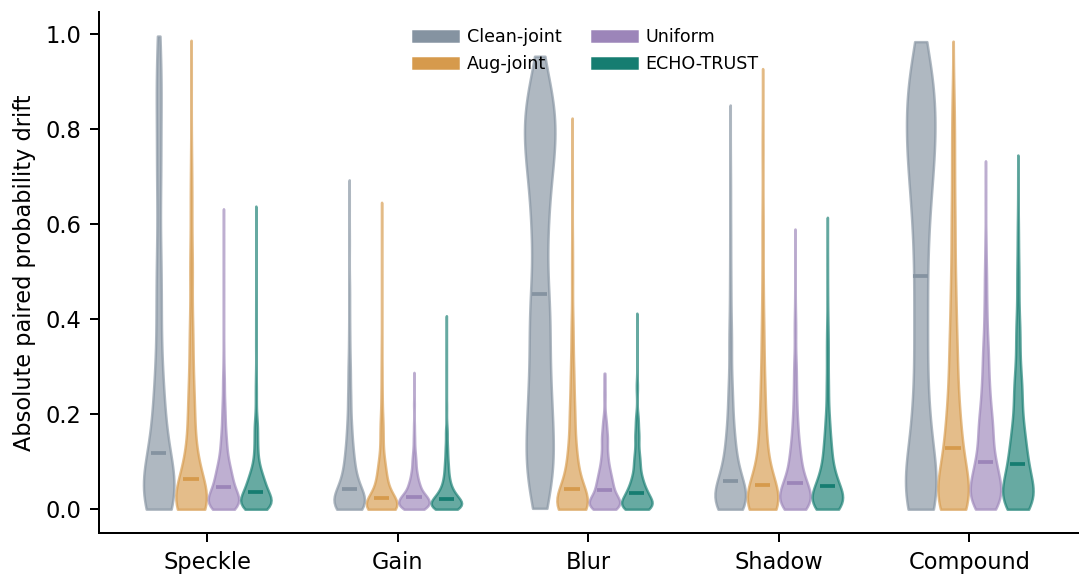}{Distributions of absolute paired probability drift across perturbation families (all severities pooled).}{violins}

\tabfile{boot}{Paired source-image bootstrap Brier differences on held-out perturbations (\method{} minus baseline; 95\% percentile intervals).}{boot}
\tabfile{boot_uniform}{Paired Brier differences between \method{} and Uniform fusion across pooled test groups.}{boot_uniform}
\figfile{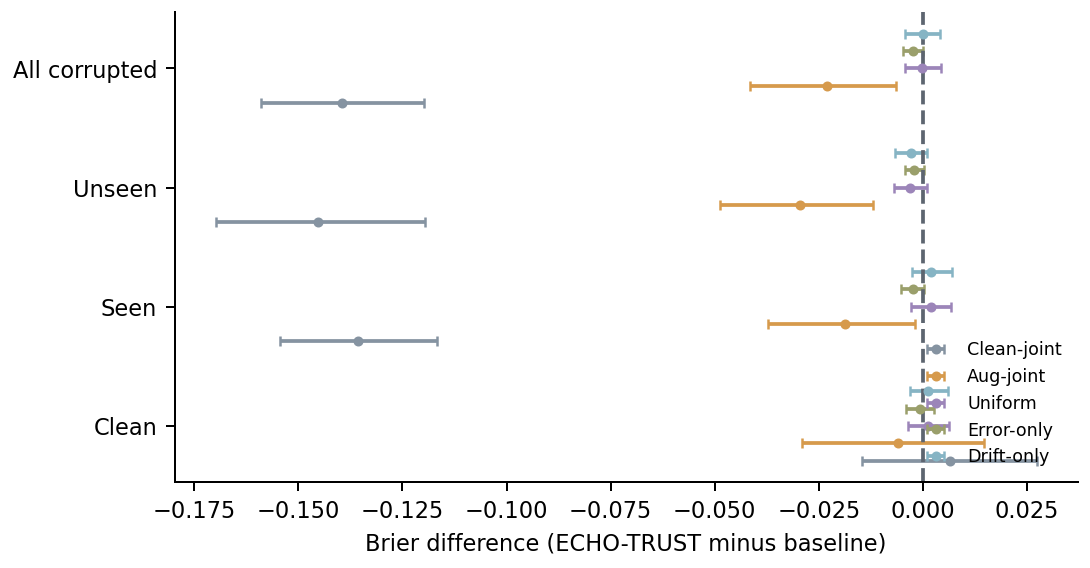}{Forest plot of paired source-image bootstrap Brier differences and 95\% percentile intervals.}{forest}

\subsection{Clustered Bootstrap Uncertainty and Ablation}
Source-image-clustered bootstrap intervals (Table~\ref{tab:boot}; Figure~\ref{fig:forest}) confirm statistically consistent unseen-family Brier gains for \method{} over Clean-joint ($-0.1452$, 95\% CI $[-0.1699, -0.1197]$) and Aug-joint ($-0.0295$, $[-0.0487, -0.0121]$). In contrast, the difference against Uniform fusion is $-0.0032$ ($[-0.0069, 0.0010]$) and against Error-only routing is $-0.0021$ ($[-0.0044, 0.0001]$), both spanning zero. Across all corrupted observations (Table~\ref{tab:boot_uniform}), the mean difference versus Uniform is $-0.00018$ ($[-0.00425, 0.00420]$), confirming that multiscale diversity and augmentation account for most of the robustness gain while the incremental benefit of adaptive routing remains statistically uncertain.

\section{Discussion}

\subsection{Multiscale Diversity versus Adaptive Routing}
Separating coarse appearance, texture, and oriented structure into independent low-capacity experts yields substantial robustness gains over a single augmented joint-feature classifier. While \method{} learns interpretable, condition-responsive allocations and achieves the lowest unseen-family Brier score and NLL, the narrow and uncertain margin over Uniform fusion reflects the convexity bound in~\eqref{eq:bound}: concentrating weights on estimated low-risk experts can sacrifice error-cancellation diversity when router estimates are noisy in small cohorts.

\subsection{Limitations and Data Ethics}
Several limitations bound this study. First, BreastMNIST comprises 780 low-resolution ($28 \times 28$) ultrasound crops (156 test scans) without patient identifiers, preventing patient-clustered inference and limiting statistical power. Second, our handcrafted multiscale logistic experts isolate routing mechanics rather than competing with high-resolution deep ultrasound backbones. Third, digital perturbations probe image-domain robustness rather than physics-based acoustic speckle, probe gain, or multi-center clinical scanner shift. Fourth, reliability regressors trained on out-of-fold experts experience a mild distribution shift when paired with final refitted experts, and malignant sensitivity at the fixed 0.5 threshold remains modest.

All experiments exclusively use the publicly released, de-identified BreastMNIST benchmark derived from clinical breast ultrasound scans~\cite{aldhabyani2020,yang2023}; no new human subjects were recruited, no clinical interventions were performed, and no protected health information was accessed.

\section{Conclusion}
We presented \method, a cross-fitted multiscale evidence router that estimates supervised Brier error and paired intervention-induced probability drift from a single observed ultrasound scan to drive entropy-regularized expert fusion. On real clinical breast ultrasound imagery from BreastMNIST (BUSI), \method{} substantially improves robustness over clean-trained and augmented joint-feature classifiers and achieves the lowest Brier score and NLL on strictly held-out shadow-like and compound perturbations. At the same time, source-clustered bootstrap intervals show that incremental gains over uniform multiscale fusion remain statistically uncertain, underscoring the importance of separating representation diversity from adaptive routing in small-sample medical imaging benchmarks.

\bibliographystyle{IEEEtran}
\bibliography{references}

\end{document}